\documentclass[10pt,twocolumn,letterpaper]{article}

\usepackage{cvpr}

\usepackage{microtype}

\usepackage{algorithm}
\usepackage{algorithmic}

\makeatletter
\renewcommand\paragraph{\@startsection{paragraph}{4}{\z@}{.5em \@plus .2em \@minus .1em}{-1em}{\normalfont\normalsize\bfseries}}
\makeatother

\definecolor{cvprblue}{rgb}{0.21,0.49,0.74}
\usepackage[pagebackref,breaklinks,colorlinks,allcolors=cvprblue]{hyperref}

\title{Semi-Supervised Inverse Dynamics Models: \\ Labeling Human Videos with Robot Actions}

\author{
Junsung Park$^{1,3}$ \quad Jaehwi Song$^{1,2}$ \quad
Byeongguk Jeon$^{1,2}$ \quad Suchae Jeong$^{1,2}$\\
Sungdong Kim$^{1}$ \quad Minjoon Seo$^{1,2}$ \quad
Hyungmok Son$^{1}$ \quad Kimin Lee$^{1,2}$\\[0.5em]
\begingroup\normalsize $^{1}$Config \quad $^{2}$KAIST \quad
$^{3}$Seoul National University\endgroup{}
}

\begin{document}
\maketitle
\begin{abstract}

Human videos are a promising source of diverse and scalable data for vision-based robot learning, but they lack the action labels required to train robot policies.
An inverse dynamics model (IDM), which infers the action between consecutive observations, can recover these labels.
However, IDMs are typically trained on limited robot datasets, and the embodiment gap between humans and robots limits their accuracy on human videos. In this work, we present \textbf{Semi-Supervised IDM}, which leverages unlabeled human videos during IDM training.
We first train a teacher IDM only on robot data to generate pseudo-actions for human videos, and then co-train a student IDM on robot actions and these human pseudo-actions.
Across human videos from diverse tasks, the resulting IDM predicts actions closer to tracker-measured ground truth than an IDM trained only on robot data, and it also outperforms latent-action and visual SLAM baselines.
This improved accuracy translates directly to real-world execution: replaying the predicted actions on a real robot reproduces the demonstrated tasks. Finally, we demonstrate that a flow-based policy trained only on IDM-labeled human videos achieves real-world bimanual manipulation performance approaching that of a policy fine-tuned on robot demonstrations. By recovering metric actions from unlabeled human videos, our method makes human video a more practical, scalable data source for robot learning.
We also release 10{,}000 hours of human demonstrations with action labels generated by our IDM.
Videos, code, and the dataset are available on our \href{https://semi-supervised-idm.github.io/}{project~page}.
\par
\end{abstract}

\begin{figure}[t]
  \centering
  \includegraphics[width=\columnwidth]{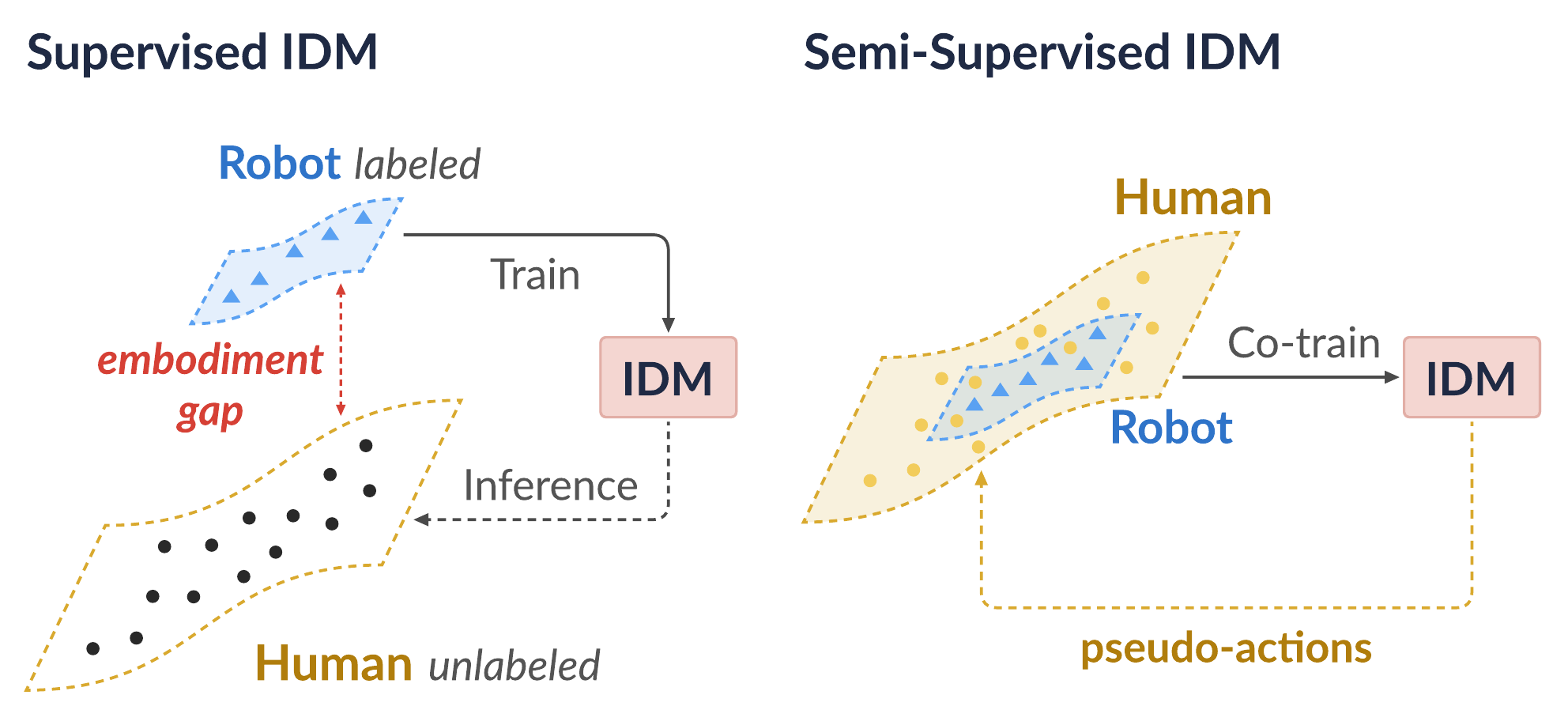}
\caption{\textbf{Semi-Supervised IDM.}
\textit{Left:} Human videos are more diverse than robot data, but an embodiment gap separates the two. A supervised IDM is trained only on robot data and then runs inference on human videos.
\textit{Right:} We use this IDM to generate pseudo-actions for human videos and then co-train a new IDM on both robot actions and pseudo-actions. This reduces the gap and improves action accuracy on human videos.}
  \label{fig:teaser}
\end{figure}

\section{Introduction}
\label{sec:intro}

Large-scale pretraining on image and video data has driven rapid progress in vision foundation models~\cite{tschannen2025siglip,assran2025v,simeoni2025dinov3}, yet robot policies such as vision-language-action (VLA) models~\cite{brohan2023rt,kim2024openvla,intelligence2025vision,nvidia2025gr00t,team2025gemini,zhao2025cot,qu2025spatialvla} remain limited by the scarcity and low diversity of robot demonstrations.
Human videos offer a scalable alternative, capturing diverse manipulation behaviors across tasks and environments, but they come without the action labels that robot policies are trained to predict.
Using them for robot learning therefore requires recovering these actions from visual observations.

Existing approaches recover actions from video through geometric tracking~\cite{campos2021orb,teed2021droid} or learned models.
Visual--inertial SLAM can recover handheld-gripper trajectories~\cite{chi2024universal}, but it requires IMU measurements, and visual tracking can fail under motion blur, occlusion, or limited texture~\cite{campos2021orb,chi2024universal}.
Latent-action models such as LAPA~\cite{ye2025latent} and CLAM~\cite{liang2025clam} learn from unlabeled videos and ground their latents in robot actions using labeled data.
Although CLAM jointly supervises its latent model with robot actions, supervision on action-free human videos in both methods comes from future-frame reconstruction, without metric action targets.

A more direct approach is to use an inverse dynamics model (IDM), which learns to predict the action between consecutive frames from action-labeled robot data~\cite{agrawal2016learning,nair2017combining,pathak2018zero}.
Because it is supervised with real robot actions, an IDM can label human videos with metric actions that a robot policy can be trained on directly~\cite{kim2023giving}.
However, the IDM is trained solely on robot data, while the videos it must label come from a different embodiment.
Since human and robot videos differ in appearance, the IDM can produce inaccurate actions on human videos.
A natural remedy would be to train the IDM on human videos as well, but these videos have no action labels to supervise it.
This raises a question:
\begin{quote}
{\em Can unlabeled human videos still be used to improve the IDM that labels them?}
\end{quote}

In this work, we introduce \textbf{Semi-Supervised IDM}, which improves metric action prediction by co-training an IDM on action-labeled robot data and unlabeled human videos (Figure~\ref{fig:teaser}).
We consider a setting in which humans collect demonstrations with a handheld gripper that mirrors the robot's end effector~\cite{chi2024universal}, recorded from a wrist-mounted camera and a front camera that observes the workspace.
This setup creates an asymmetry between the two views.
In the wrist view, the gripper appearance and camera placement are shared across domains, so an IDM trained on robot wrist views transfers well to human videos.
The front view provides additional context that further improves action prediction within each domain, but it observes a robot arm in one domain and a person in the other, so its benefit does not carry over from robot data to human videos.
Our key idea is to bridge this gap with pseudo-actions: a wrist-only \emph{teacher} IDM labels human videos, and a \emph{student} IDM with an added front view is co-trained on robot actions and these pseudo-actions, so that the benefit of the front view carries over to human videos.

We implement this idea in two training stages. In Stage~1, we train a \emph{teacher} IDM on action-labeled robot data using only the wrist views and use it to generate pseudo-actions for human videos. In Stage~2, we co-train a \emph{student} IDM on robot data and these human pseudo-actions, using both wrist and front views. Since human videos can be collected at a larger scale and in more diverse environments than robot data, co-training on them allows the student IDM to adapt to a wider range of human observations.

We evaluate action prediction on 500 human episodes spanning 200 tasks, with tracker-measured ground truth. Our method reduces cumulative translation error by \textbf{23\%} relative to the teacher IDM and outperforms latent-action and visual SLAM baselines.
The predicted actions can also be replayed directly on a real robot: across three manipulation tasks, our IDM raises the average progress success rate from \textbf{23\%} for the teacher IDM to \textbf{66\%}.
Finally, we use these actions to train a flow-based policy using only human demonstrations for both pretraining and fine-tuning. Across four real-world tasks, it achieves an average progress success rate of \textbf{57\%}, approaching the \textbf{70\%} obtained by fine-tuning the same pretrained policy on an equal number of robot demonstrations.

Together, these results show that better action labels from human videos lead to both more faithful robot replay and stronger policies learned from human demonstrations.
More broadly, they suggest that unlabeled human videos can serve not only as training data for the policy but also as training data for the IDM itself, making them a more practical and scalable data source for robot learning.

\section{Related Work}
\label{sec:related}

\makeatletter
\newcommand\rwparagraph{\@startsection{paragraph}{4}{\z@}{.5em \@plus .2em \@minus .1em}{-.28em}{\normalfont\normalsize\bfseries}}
\makeatother

\rwparagraph{Human demonstrations} are collected with handheld grippers that match the robot's end effector and wrist camera~\cite{chi2024universal,rayyan2025mv,ai2026hifi} or with wearable cameras or gloves~\cite{grauman2024ego,kareer2025egomimic,tao2025dexwild,hoque2025egodex,qiu2025humanoid}.
Policies learn from them through co-training or pretraining~\cite{kareer2025egomimic,tao2025dexwild,yuan2025motiontrans,kareer2025emergence,bi2026h,config2026techpreview}.
To support transfer, prior work aligns representations across embodiments~\cite{punamiya2025egobridge,liu2026umi,zhu2026harp,zhang2026clap} or edits or synthesizes observations~\cite{rayyan2025mv,lepert2025phantom,lepert2025masquerade,freeman2026warped}.

\rwparagraph{Inverse dynamics models} (IDMs) predict the action between two observations.
They support imitation from observation~\cite{torabi2018behavioral}, semi-supervised offline reinforcement learning~\cite{zheng2023semi}, and action recovery from generated videos~\cite{du2023learning,jang2025dreamgen,nvidia2025gr00t}.
Most closely related, Giving Robots a Hand~\cite{kim2023giving} labels human wrist-camera videos with an IDM trained only on robot data, whereas we also train the IDM on the unlabeled human videos that it must label.

\rwparagraph{Visual odometry and SLAM} recover camera motion from visual correspondences and geometric optimization~\cite{scaramuzza2011visual,cadena2016past,campos2021orb}.
Recent methods add learned pose estimation and matching~\cite{wang2020tartanvo,teed2021droid,teed2023deep} or learned 3D geometry~\cite{wang2024dust3r,wang2025vggt,murai2025mast3r}.
UMI~\cite{chi2024universal} recovers handheld-gripper trajectories with visual--inertial SLAM, but tracking can fail under motion blur, occlusion, or limited texture~\cite{campos2021orb,chi2024universal}.
Our IDM instead predicts metric motion directly from two frames, without tracking the camera over the whole video.

\rwparagraph{Latent-action models} learn transition representations from videos without recorded actions, often by predicting future observations~\cite{edwards2019imitating,schmidt2024learning,bruce2024genie,cui2024dynamo,schmeckpeper2020learning}.
LAPA~\cite{ye2025latent} pretrains a VLA on latent actions, and CoMo~\cite{yang2026como} uses latent motion for human--robot policy co-training.
CLAM~\cite{liang2025clam} also supervises its latent IDM and decoder with ground-truth robot actions.
Other work adds optical flow, geometry, cross-embodiment alignment~\cite{bu2026laof,xie2026geolam,chen2026learning}, or multiple views~\cite{lee2026mvp,wan2026multiview,hausdorfer2026multiview}.
These methods use unlabeled videos to learn intermediate action representations, whereas we use them to train metric action prediction itself through pseudo-actions.

\rwparagraph{Semi-supervised learning} includes self-training methods that use model predictions as supervision on unlabeled data, often training a student on perturbed inputs~\cite{lee2013pseudo,sohn2020fixmatch,xie2020self}.
Related methods transfer supervision across domains~\cite{zou2018domain,hoyer2022daformer,yang2024depthb} or across views and modalities~\cite{blum1998combining,clark2018semi,gupta2016cross,xue2021multimodal}.
XVO~\cite{lai2023xvo} applies self-training to visual odometry using unlabeled driving videos.
While VPT~\cite{baker2022video} and SemiVLA~\cite{he2026semi} use pseudo-actions to train policies, we use them to train the IDM itself, with an additional front view that the teacher does not use.

\section{Method}
\label{sec:method}

In this section, we introduce Semi-Supervised Inverse Dynamics Models, a method that improves metric action prediction on human videos by training an IDM on pseudo-labeled human videos alongside action-labeled robot data.
We first describe the problem setup (Section~\ref{sec:method:setup}) and then detail the teacher--student scheme, in which a teacher IDM pseudo-labels unlabeled human videos and a student IDM is co-trained on these pseudo-labels together with robot data (Section~\ref{sec:method:ssidm}).

\subsection{Problem Setup}
\label{sec:method:setup}

\begin{figure}[t]
  \centering
  \includegraphics[width=\columnwidth]{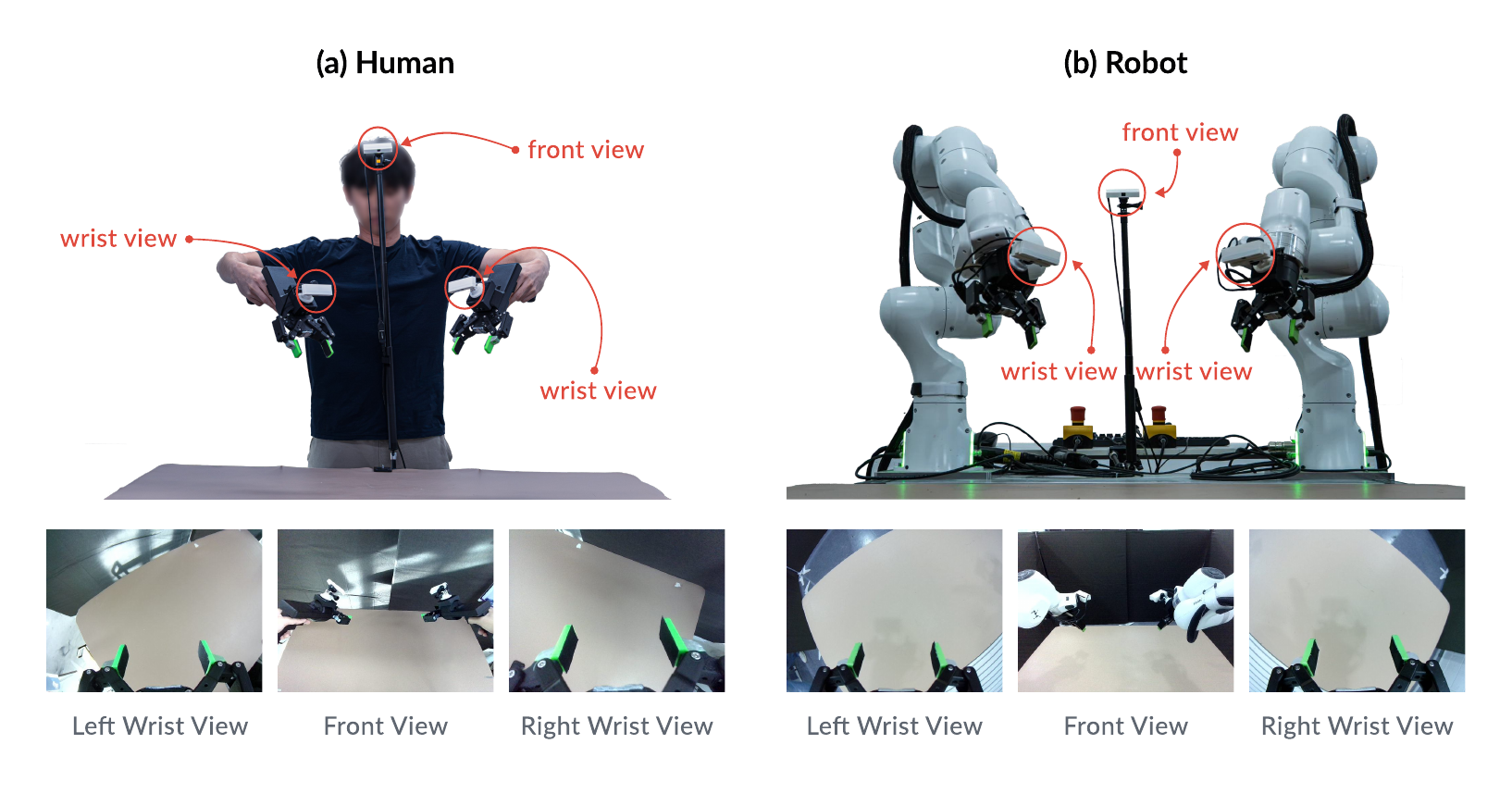}
  \caption{\textbf{Workspace setup.} (a) Human setup with handheld grippers and (b) robot setup with Robotiq 2F-85 grippers. Bottom: the left wrist, front, and right wrist views recorded in each setup.}
  \label{fig:setup}
\end{figure}

\paragraph{Data collection setup.}
We collect bimanual robot demonstrations with Robotiq 2F-85 grippers~\cite{robotiq2026manual} and human demonstrations with handheld grippers (Figure~\ref{fig:setup}), which let us record in diverse environments without a robot.
To make the wrist views look alike across domains, the handheld grippers share the finger design of the robot grippers, and we place the wrist cameras at the same positions relative to the fingers in both setups.
Both setups record left and right wrist views and a front view of the workspace. We denote by $o_t$ the observation at time step $t$: a single image that stacks the camera views an IDM takes as input, either the two wrist views (\emph{2-view}) or all three views (\emph{3-view}).

\paragraph{Action representation.}
For each arm, let $T_t\in\mathrm{SE}(3)$ denote the pose of its flange (the mounting point of the gripper) at time step $t$ in a fixed reference frame.
We define the motion of each arm over $k$ time steps as its flange pose at $t+k$ expressed in the flange frame at $t$, $T_t^{-1}\,T_{t+k}$.
This relative pose does not depend on the reference frame, so we define it in the same way for the handheld grippers.
As a result, an action predicted from a human video can be executed directly on the robot.
Each arm's action consists of the three translation components of this relative pose, its rotation as roll, pitch, and yaw angles in radians, and the gripper state at $t+k$.
Concatenating the actions of the two arms yields the action $a\in\mathbb{R}^{14}$ from $t$ to $t+k$.

\begin{figure*}[t]
  \centering
  \includegraphics[width=0.9\linewidth]{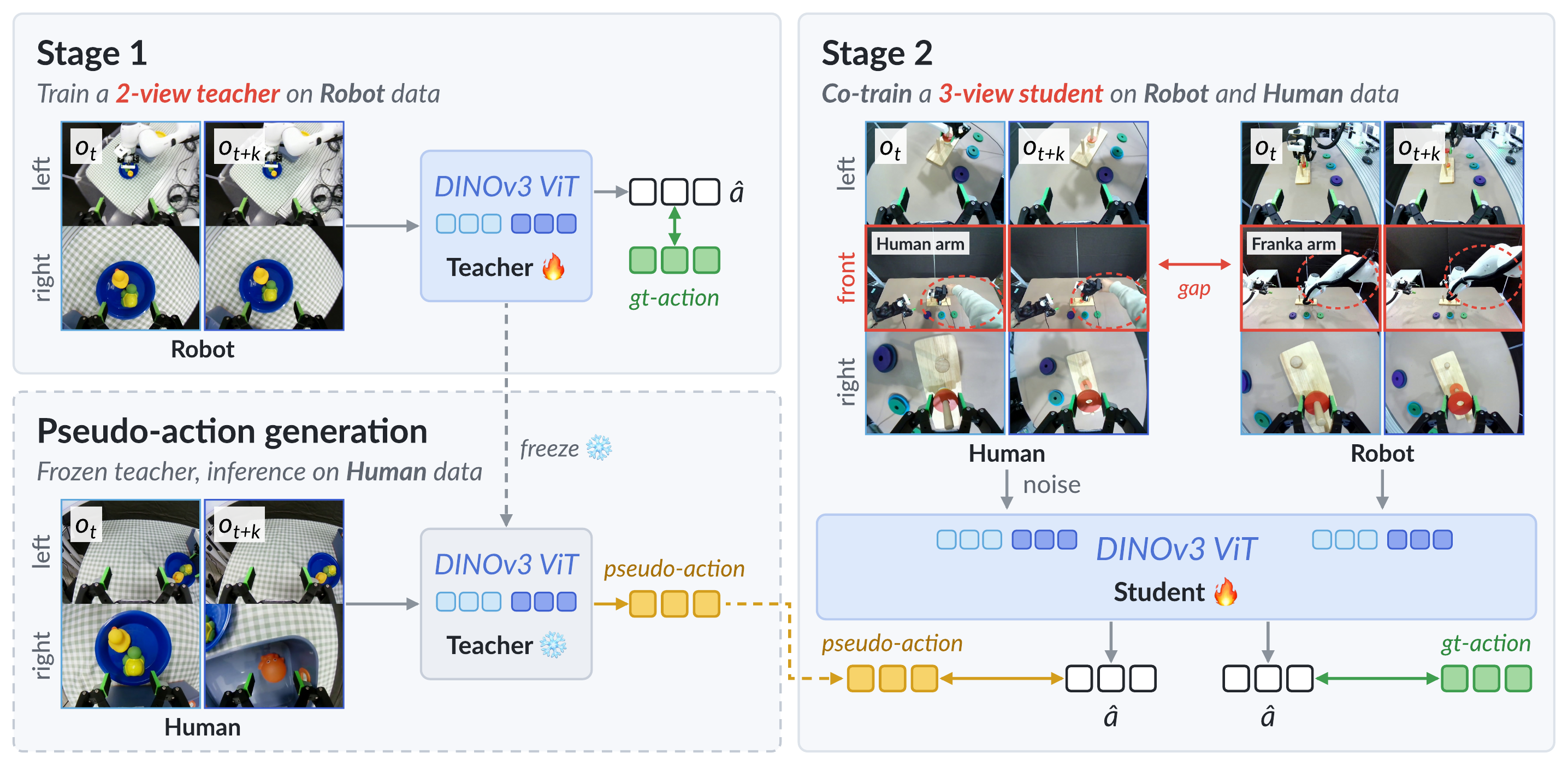}
  \caption{\textbf{Two-stage training.}
  \textit{Stage 1:} We train a 2-view teacher IDM on robot data using both wrist views.
  \textit{Pseudo-action generation:} The frozen teacher IDM predicts pseudo-actions from human videos.
  \textit{Stage 2:} We co-train a 3-view student IDM on ground-truth robot actions and human pseudo-actions, using both wrist views and an additional front view.}
  \label{fig:overview}
\end{figure*}

\paragraph{Problem formulation.}
An IDM $f_\theta$ predicts the action $a$ between two observations $o_t$ and $o_{t+k}$ separated by a frame gap $k$:
\begin{equation}
  \hat a = f_\theta(o_t, o_{t+k}),
  \label{eq:method:idm}
\end{equation}
where $\hat a$ denotes the predicted action.
Unlike a policy, which predicts future actions from the current observation, an IDM observes both the start and end of a transition and infers the motion between them.
We consider two sources of training data. Robot data $\mathcal{D}_{R}=\{(o_t,o_{t+k},a)\}$ come with recorded actions, whereas human videos $\mathcal{D}_{H}=\{(o_t,o_{t+k})\}$ do not.
A common approach~\cite{kim2023giving} trains the IDM only on $\mathcal{D}_{R}$ and uses it to label human videos, so its accuracy on them relies entirely on transfer across the embodiment gap.
We instead aim to learn an IDM that accurately labels human videos by training on both $\mathcal{D}_{R}$ and $\mathcal{D}_{H}$.

\subsection{Semi-Supervised IDM}
\label{sec:method:ssidm}
To leverage the scale and diversity of human videos, which lack action labels, we adopt a two-stage teacher--student scheme (Figure~\ref{fig:overview}).
The full procedure is summarized in Algorithm~\ref{alg:ssidm} (Appendix~\ref{sec:supp:algorithm}).
In Stage 1, we train a \emph{teacher} IDM on robot data using only the two wrist views (2-view) and use it to generate pseudo-actions for human videos.
In Stage 2, we co-train a \emph{student} IDM on ground-truth robot actions and these pseudo-actions, using both wrist views and an additional front view (3-view).

\paragraph{Stage 1: 2-view teacher IDM.}
\label{sec:method:teacher}
Because the teacher is trained only on robot data, its pseudo-actions are only as accurate as its transfer to human videos. We therefore restrict the teacher's observation $o_t$ to the {\em two wrist views} (Stage 1 in Figure~\ref{fig:overview}), which look similar across human and robot recordings. We exclude the front view because it directly exposes the different embodiments.

To extract fine-grained visual features for precise action prediction, the teacher uses a DINOv3-pretrained ViT-L/16~\cite{simeoni2025dinov3} as the backbone, followed by a linear action head.
We concatenate the patch tokens of $o_t$ and $o_{t+k}$ and process them in a single transformer pass, so that attention spans all views at both time steps.
We model each action component as a distribution over 256 uniform bins, and the predicted action $\hat a$ is the expectation of this distribution over the bin centers.

We train the model with the Gaussian histogram loss (HL-Gauss)~\cite{imani2018improving}: the cross-entropy between each predicted distribution and a Gaussian centered on its target value, discretized over the same bins.
We denote this loss on a pair $(o_t,o_{t+k})$ with target action $a$ by $\ell_\theta(o_t,o_{t+k},a)$ and give its exact form in Appendix~\ref{sec:supp:idm}.
To include larger motions, we uniformly sample a frame gap $k\in\{1,\ldots,8\}$ for each anchor frame $t$ of the robot data and train on the resulting pairs $(o_t, o_{t+k})$, where the target $a$ is computed from the recorded flange poses at $t$ and $t+k$ (Section~\ref{sec:method:setup}).
Once the teacher $f_{\theta_T}$ is trained on $\mathcal{D}_R$, we freeze its weights.

Unlike robot pairs, human pairs are formed from adjacent frames, $(o_t, o_{t+1})$, since larger gaps can exceed the motion range the teacher has seen in robot data. For each pair in $\mathcal{D}_H$, the frozen teacher processes the wrist views without augmentation and predicts the action of the pair, $\hat a = f_{\theta_T}(o_t, o_{t+1})$.
This predicted action is the pseudo-action of the human pair, which the student uses as its training target in Stage 2.

\paragraph{Stage 2: 3-view student IDM.}

With the pseudo-actions as targets for human videos, we co-train a 3-view student IDM $f_{\theta_S}$ on both robot and human data.
Its observation $o_t$ contains all three views (Stage 2 in Figure~\ref{fig:overview}). It shares the teacher's architecture, loss, and frame-gap sampling on robot data, but is initialized from the pretrained backbone rather than from the trained teacher.
We sample robot and human data in equal proportions and train the student with the objective
\begin{equation}
  \begin{aligned}
  \min_{\theta_S}\;
  & \tfrac12\,\mathbb{E}_{(o_t,o_{t+k},a)\sim\mathcal{D}_R}
    \big[\ell_{\theta_S}(o_t,o_{t+k},a)\big] \\
  +\; & \tfrac12\,\mathbb{E}_{(o_t,o_{t+1})\sim\mathcal{D}_H}
    \big[\ell_{\theta_S}(\mathcal{A}(o_t,o_{t+1}),\hat a)\big],
\end{aligned}
  \label{eq:method:cotrain}
\end{equation}
where $\hat a$ is the teacher's prediction for each human pair and $\mathcal{A}$ augments the human images while leaving their pseudo-action targets unchanged.

Since the human targets are the teacher's own predictions, a student with the same inputs could simply reproduce them.
Following noisy self-training~\cite{xie2020self}, we make the student differ from the teacher in three ways:
\textbf{(1) \textit{Additional front-view input.}}
The student also observes the front view that was withheld from the teacher.
Unlike the wrist views, which capture only the local scene around the fingers, the front view provides global context on the task and the overall motion.
Because human videos now come with action targets, the student can learn to exploit this context directly from human data.
\textbf{(2) \textit{Noise on human inputs.}}
$\mathcal{A}$ applies random color jitter and Gaussian blur to each human pair, with the same parameters for $o_t$ and $o_{t+1}$, so the student must recover the teacher's targets from perturbed observations. \textbf{(3) \textit{Hard pseudo-actions.}} Following self-training with hard targets~\cite{lee2013pseudo,sohn2020fixmatch}, the student learns from the teacher's continuous point estimates rather than its full predictive distributions~\cite{hinton2015distilling}. It therefore treats each pseudo-action $\hat a$ exactly like a recorded robot action and builds its HL-Gauss target in the same way.

\section{Action Accuracy Evaluation}
\label{sec:exp}

\begin{figure*}[t]
  \centering
  \includegraphics[width=1.0\textwidth]{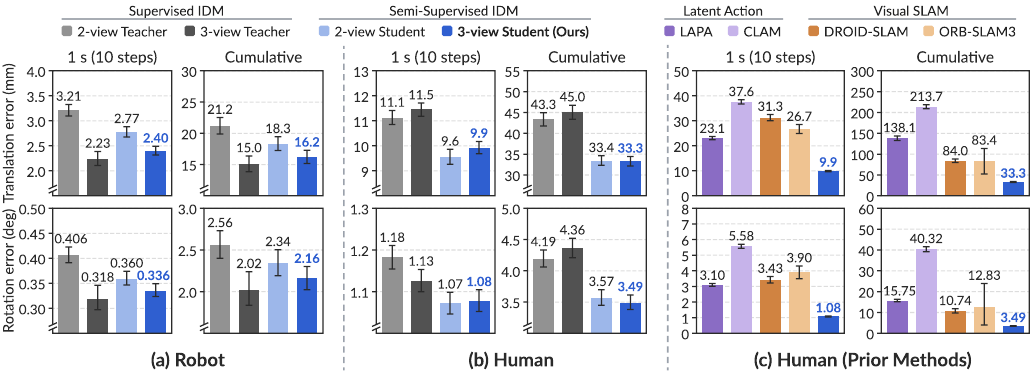}
  \caption{\textbf{Action accuracy on human videos and robot data.}
  Error of each IDM's predicted motion against ground truth on (a)~held-out robot episodes and (b)~human episodes.
  (c)~Comparison of our 3-view student IDM with latent-action and visual SLAM methods on the same human episodes.
  ORB-SLAM3 is scored only on windows where it returns valid poses (Appendix~\ref{sec:supp:slam}).
  Columns: motion over 1 second (10 steps) and cumulative motion from the first frame.
  Bars: mean over episodes; error bars: 95\% bootstrap confidence intervals.}
  \label{fig:vive_main}
\end{figure*}

We first evaluate how accurately our IDM predicts actions on human videos, using tracker-measured motion as ground truth.
After describing the evaluation setup (Section~\ref{sec:exp:eval}), we compare teacher and student IDMs to disentangle the contributions of the front view and co-training (Section~\ref{sec:exp:labels}), and then compare our IDM against latent-action models and visual SLAM (Section~\ref{sec:exp:prior}).
Finally, we analyze how co-training shapes the IDM's representations of human and robot data, and whether the 3-view student actually uses the front view on human videos (Section~\ref{sec:exp:analysis}).

\subsection{Evaluation Setup}
\label{sec:exp:eval}

\paragraph{Models and baselines.}
We evaluate four variants of our IDM that differ along two axes: input views (2-view or 3-view) and training data (robot data only, or robot data plus pseudo-labeled human videos).
The two teachers are trained on approximately 700 hours of robot data only. The two students are co-trained on the same robot data together with 2{,}000 hours of human videos pseudo-labeled by the 2-view teacher.
The 3-view student is our final model, and the other three variants serve as ablations that isolate the effects of the front view and co-training.

We further compare our final model with two families of prior methods for estimating actions from video: latent-action models and visual SLAM.
Latent-action models learn a latent action between frames from unlabeled videos by predicting future frames, and then map it to robot actions using action-labeled robot data. We evaluate LAPA~\cite{ye2025latent} and CLAM~\cite{liang2025clam}, trained with the same 3-view inputs and training data as our 3-view student (Appendix~\ref{sec:supp:latent}).
Visual SLAM estimates camera motion by tracking visual correspondences across frames. We run DROID-SLAM~\cite{teed2021droid} and ORB-SLAM3~\cite{campos2021orb} on the wrist-camera videos of the evaluation episodes (Appendix~\ref{sec:supp:slam}).

\paragraph{Evaluation data.}
We evaluate action accuracy on 500 human episodes (5.7 hours) spanning 200 tasks and 500 held-out robot episodes (6.7 hours). As ground truth, we use VIVE tracker~\cite{htc2021vivetracker} poses for human episodes and the recorded actions for robot episodes. Video frames and tracker samples are timestamped on the same host clock, and each frame is paired with the nearest tracker sample. Since the tracker frame differs from the flange frame, we estimate a tracker-to-flange transform per recording block and arm through hand--eye calibration~\cite{tsai1989new}, separately for each method using its own predicted motions. With the tracker mounted on a robot arm and compared against its forward kinematics, the tracker's error is 0.94\,mm / 0.36\textdegree{} at 1 second and 1.78\,mm / 0.50\textdegree{} for cumulative motion; this error is nearly zero-mean noise shared by all methods and does not bias the comparisons (Appendix~\ref{sec:supp:tracker}).

\paragraph{Metrics.}
We evaluate actions at 10\,Hz using Euclidean translation error in millimeters and geodesic rotation error in degrees. We report errors over 1 second (10 composed steps) and for cumulative motion from the first frame of each episode. Errors are averaged over valid windows from both arms within each episode, then across episodes.

\begin{figure*}[t]
  \centering
  \includegraphics[width=1.0\textwidth]{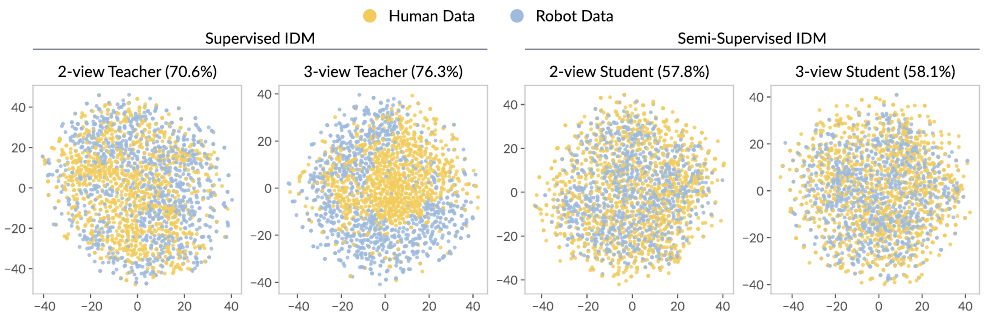}
  \caption{\textbf{Human and robot latents at matched action labels.}
t-SNE visualization of each IDM's latents for matched human and robot windows, with each panel embedded independently.
Numbers in parentheses give the fraction of each window's 10 nearest neighbors in the latent space that come from the same domain (50\% = balanced mixing).}
  \label{fig:latent_tsne}
\end{figure*}

\subsection{Comparison of Teacher and Student IDMs}
\label{sec:exp:labels}
Figure~\ref{fig:vive_main} (a) and (b) report the translation and rotation errors of the IDMs on robot data and human videos, respectively.

\paragraph{Co-training gains.}
Figure~\ref{fig:vive_main} (b) shows that co-training with pseudo-labeled human videos substantially improves accuracy on human videos.
Compared with the robot-only teacher that uses the same input views, the student reduces cumulative translation and rotation errors by 23\% and 15\% with 2-view inputs, and by 26\% and 20\% with 3-view inputs.
These gains do not come at the cost of robot accuracy, even though half of the students' training samples come from human videos: the 2-view student is more accurate than its teacher on all robot metrics (e.g., 14\% lower cumulative translation error), and the 3-view student stays within 8\% of its teacher.
As a result, our 3-view student outperforms the 2-view teacher, the robot-only model that produced its pseudo-actions, in both domains, reducing cumulative translation error by \textbf{23\%} on human videos and by \textbf{24\%} on robot data.
We analyze these gains further in Section~\ref{sec:exp:analysis}.

\paragraph{Front-view transfer to human videos.}
We train the teacher on wrist views only (Section~\ref{sec:method:teacher}) because they look similar across human and robot domains, whereas the front view sees a robot arm in one domain and a person in the other.
Indeed, adding the front view makes the 3-view teacher the most accurate IDM on all robot metrics but the least accurate on human videos in cumulative translation and rotation.
Co-training removes this trade-off: trained on human videos with the 2-view teacher's pseudo-actions, the 3-view student matches the 2-view student on human videos while being more accurate on robot data.
Thus, the 2-view teacher provides reliable labels for human videos, and the 3-view student still gains the front view's benefit on robot data.

\subsection{Comparison with Prior Methods}
\label{sec:exp:prior}

\paragraph{Latent-action IDMs.}
LAPA~\cite{ye2025latent} represents latent-action learning without any action labels: it learns latent actions through future-frame reconstruction and uses robot actions only to decode them. CLAM~\cite{liang2025clam} further grounds the latents by supervising the latent IDM and action decoder with ground-truth robot actions (Appendix~\ref{sec:supp:latent}). In both methods, however, human videos are supervised only through reconstruction, without metric action targets.
As shown in Figure~\ref{fig:vive_main} (c), our 3-view student outperforms both methods on all four metrics, reducing cumulative translation error by 76\% compared with LAPA, the stronger baseline. Despite being trained on the same human videos as our student, both methods are less accurate than even our 2-view teacher, which is trained only on robot data (Figure~\ref{fig:vive_main} (b)).
Both methods are also far less accurate than our student on held-out robot data, even though we train them with ground-truth robot actions.
On human videos, their errors are consistent with information loss in the latent bottleneck~\cite{yoshimoto2026flexlam} (Appendix~\ref{sec:supp:latent}): CLAM predicts only about half of the true motion, while LAPA has a direction error three times that of our student. Thus, grounding latent actions with robot actions is not enough, since the latent bottleneck itself limits precision.

\paragraph{Visual SLAM.}
ORB-SLAM3~\cite{campos2021orb} estimates camera motion from sparse ORB feature correspondences, whereas DROID-SLAM~\cite{teed2021droid} combines learned dense correspondences with dense bundle adjustment.
We run both on each wrist video with the gripper region removed, since the gripper stays fixed in view and violates SLAM's static-scene assumption, and fit the monocular scale to ground truth per episode and arm (Appendix~\ref{sec:supp:slam}).
Even with this scale fitting and poses optimized over the whole video, both methods are less accurate than our 3-view student, which reduces cumulative translation error by 60\% relative to DROID-SLAM. ORB-SLAM3 returns valid poses for only 40\% of the 1-second windows, so it cannot label most of the data.

Both methods also produce large errors in some windows, which we attribute to the conditions of wrist views during manipulation.
Nearby objects often occupy much of the view and leave few stable background features, and limited image detail further hinders correspondence estimation.
The manipulated object also moves, which violates the static-scene assumption of SLAM.
These conditions differ from those of standard SLAM benchmarks.
In contrast, our IDM is trained with action supervision on manipulation videos in which the gripper and moving objects are in view, so it does not depend on a static background.

\subsection{Further Analysis}
\label{sec:exp:analysis}

\begin{figure*}[t]
  \centering
  \includegraphics[width=1.0\textwidth]{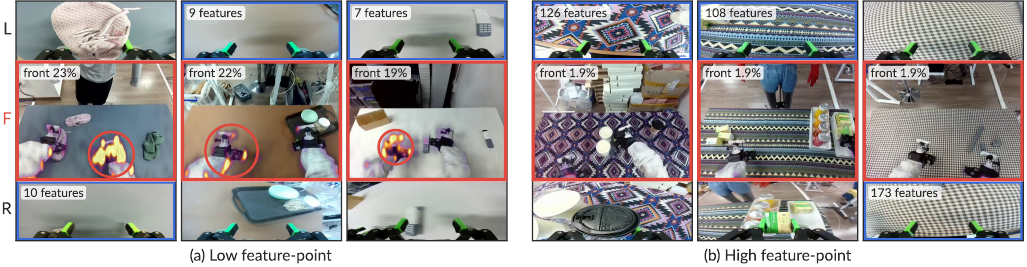}
  \caption{\textbf{Front-view attribution of the 3-view student IDM.}
Each column shows a human frame pair in the left wrist (L), front (F), and right wrist (R) views.
The analyzed arm's wrist view is outlined in blue, and its gripper is circled in red.
(a)~Samples with the largest front-view share among those with at most 10 feature points in that wrist view.
(b)~Typical samples with more than 80 feature points.
Labels: number of feature points and front-view share of the predicted motion.
Heatmaps: pixel-level attributions on one color scale (Appendix~\ref{sec:supp:front}).}
\label{fig:front_grid}
\end{figure*}

Section~\ref{sec:exp:labels} shows that co-training improves action prediction on human videos for both students.
To understand where these gains come from, we analyze the effects of co-training and the front view in turn.

\paragraph{Effect of co-training.}
\label{sec:analysis:cotrain}

To examine whether co-training reduces the domain gap, we test whether each IDM represents the same motion similarly in human and robot videos. We sample windows of two adjacent frames from 300 held-out human--robot recording pairs, match human and robot windows with nearly the same action, and take the input to each IDM's action head as the latent representation of a window (details in Appendix~\ref{sec:supp:tsne}).

Figure~\ref{fig:latent_tsne} shows t-SNE~\cite{vandermaaten2008visualizing} visualizations of these latents: human and robot windows are separated in the teachers but mixed in the students. We quantify this by the fraction of each window's nearest neighbors that come from the same domain, where 50\% indicates full mixing. Co-training lowers this fraction from 70.6\% (2-view) and 76.3\% (3-view) in the teachers to 58\% in both students. Between the teachers, the 3-view teacher is more strongly separated, indicating that the front view widens the domain gap and supporting our choice of a 2-view teacher (Section~\ref{sec:method:teacher}). These results suggest that co-training reduces the domain gap, consistent with the accuracy gains on human videos in Section~\ref{sec:exp:labels}. However, the two students mix similarly, so this analysis does not reveal whether the 3-view student uses the front view, which we examine next.

\begin{figure*}[t]
  \centering
  \includegraphics[width=0.95\textwidth]{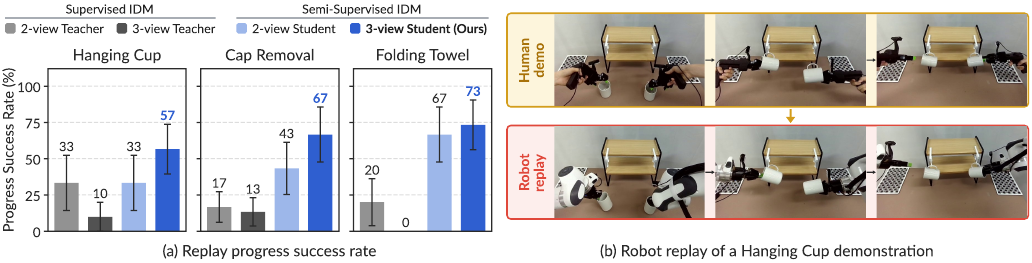}
  \caption{\textbf{Robot replay of predicted actions.}
  (a)~Progress success rate on three tasks. Each IDM is evaluated on the same five human demonstrations per task, with three replays per demonstration.
  Bars show the mean demonstration score; error bars show one standard error across the five demonstration scores (Appendix~\ref{sec:supp:replay}).
  (b)~A human Hanging Cup demonstration and its robot replay.}
  \label{fig:robot_replay}
\end{figure*}

\paragraph{Effect of the front view.}
\label{sec:analysis:front}
Since human pseudo-actions come from the 2-view teacher, the 3-view student could reproduce them without using the front view.
We therefore test whether the student draws on the front view when predicting actions from held-out human videos.

We measure the visual evidence in the wrist views by the number of Shi--Tomasi feature points~\cite{shi1994good}, and quantify each view's share of the predicted motion with Shapley attributions~\cite{shapley1953value,lundberg2017unified} over the three views (Appendix~\ref{sec:supp:front}).
The student assigns a larger share of its prediction to the front view when fewer wrist-view feature points are available (Figure~\ref{fig:supp:front}).
In Figure~\ref{fig:front_grid} (a), where the analyzed wrist view has at most 10 feature points, the front view's share reaches 19--23\%, whereas in Figure~\ref{fig:front_grid} (b), with more than 80 feature points, it is 1.9\%.
To visualize where the spatial evidence lies, Figure~\ref{fig:front_grid} uses Integrated Gradients~\cite{sundararajan2017axiomatic} at the pixel level and shows that, in the examples of (a), front-view attributions concentrate on the moving arm and gripper.

These results indicate that the 3-view student uses front-view motion cues in human videos, even though no human training label depends on the front view.
This suggests that co-training transfers the ability to use front-view information from action-labeled robot data to human videos.

\section{Real-Robot Evaluation}
\label{sec:robot}

\begin{figure*}[t]
  \centering
  \includegraphics[width=0.95\textwidth]{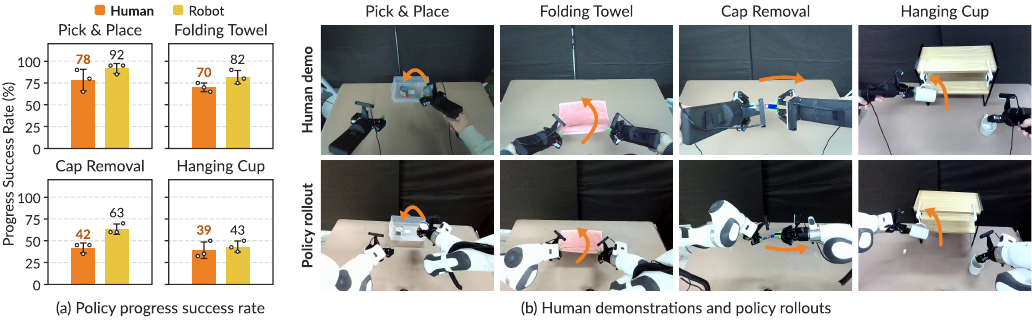}
  \caption{\textbf{Downstream policy performance.}
  (a)~Progress success rate of policies fine-tuned on 100 human demonstrations or 100 robot demonstrations.
  Bars: mean over three random seeds; error bars: $\pm 1$ standard deviation across seeds; dots: individual seeds, each averaged over its 10 runs.
  (b)~A human demonstration used for training (top) and a rollout of the policy trained on human demonstrations (bottom), at the same stage of each task.
  Arrows mark the motion at that moment.}
  \label{fig:policy}
  \vspace{-0.1in}
\end{figure*}

We next test whether the actions predicted by our IDM can support real-world robot manipulation.
We first replay the predicted actions directly on a robot, to check whether the accuracy gains measured offline carry over to physical execution (Section~\ref{sec:exp:replay}).
We then use these actions for their intended purpose, training a robot policy on IDM-labeled human demonstrations without any robot demonstrations, and compare it with a policy fine-tuned on robot teleoperation data (Section~\ref{sec:exp:policy}).
Both experiments report the progress success rate: we divide each task into subgoals and score each run by the fraction of subgoals it completes (Appendix~\ref{sec:supp:progress}).

\subsection{Robot Replay of Predicted Actions}
\label{sec:exp:replay}

To test whether the predicted actions are accurate enough to reproduce a demonstrated task, we replay them directly on a real robot.
We evaluate three tasks, Hanging Cup, Cap Removal, and Folding Towel, replaying the same human demonstrations for all four IDMs in the same environment.
We align only the initial flange pose, using a fixed ChArUco board~\cite{opencvcharuco} and the calibrated rigid camera--flange transform.
Every later waypoint is obtained by chaining the predicted actions, so prediction errors accumulate along the trajectory without correction.
Appendix~\ref{sec:supp:replay} details the initialization, waypoint controller, and scoring.

As shown in Figure~\ref{fig:robot_replay}, the 3-view student achieves the highest progress success rate on all three tasks, raising the average from \textbf{23\%} with the 2-view teacher to \textbf{66\%}.
This shows that more accurate actions lead to more faithful robot replay.
Adding the front view also raises the average from 48\% for the 2-view student to 66\%, even though the two students have similar average errors (Section~\ref{sec:exp:labels}).
This is consistent with the 3-view student relying on the front view when wrist-view features are scarce (Section~\ref{sec:analysis:front}).

\subsection{Policy Learning from Human Demonstrations}
\label{sec:exp:policy}

The replay results show that our IDM labels are accurate enough to reproduce demonstrated tasks on a robot.
Beyond replay, we test whether IDM-labeled human demonstrations can be used to train a robot policy without teleoperation.
To this end, we compare a policy trained only on these human demonstrations with one fine-tuned on an equal number of robot demonstrations.

We use a flow-based policy that takes three camera images and a language instruction as input and predicts action chunks with flow matching~\cite{lipman2023flow}.
We first pretrain the policy for one epoch on 8{,}000 hours of human demonstrations labeled by our 3-view student.
For each of four bimanual manipulation tasks, Pick \& Place, Folding Towel, Cap Removal, and Hanging Cup, we then fine-tune this pretrained policy under identical training settings on either 100 IDM-labeled human demonstrations (\emph{Human}) or 100 teleoperated robot demonstrations with recorded actions (\emph{Robot}).
Thus, the Human policy uses no robot data during pretraining or fine-tuning.
At inference, we convert the flange motions predicted by each policy into robot control commands~\cite{lee2026space}.
We repeat each fine-tuning run with three random seeds and run each resulting policy 10 times per task. Appendix~\ref{sec:supp:policy} details the architecture and training settings and reports the results of each task.

As shown in Figure~\ref{fig:policy}, the Human policy reaches an average progress success rate of \textbf{57.3\,$\pm$\,4.4\%} across the four tasks without using any robot data, approaching the \textbf{70.0\,$\pm$\,3.2\%} achieved by the Robot policy.
Pretraining on large-scale human demonstrations is essential to this result: without it, the same 100 human demonstrations yield 0\% on all four tasks.
The pretrained policy without fine-tuning also scores 0\% (Appendix~\ref{sec:supp:policy}), indicating that pretraining provides general manipulation priors, while fine-tuning adapts them to each task.
Together, these results show that our IDM makes human demonstrations usable for both large-scale pretraining and task-specific fine-tuning, enabling robot policy learning without any teleoperated robot demonstrations.

\section{Conclusion}
\label{sec:conclusion}

We introduced Semi-Supervised Inverse Dynamics Models, which are co-trained on action-labeled robot data and human videos pseudo-labeled by a teacher model.
The resulting IDM predicts actions on human videos more accurately than latent-action models, visual SLAM, and a model trained only on robot data.
Its labels are accurate enough to replay human demonstrations on a real robot.
We also show that a flow-based policy can be pretrained and fine-tuned entirely on IDM-labeled human demonstrations, without any teleoperated robot demonstrations.
These results suggest that unlabeled human videos are useful not only for training policies but also for improving the IDM that labels them, making human video a more practical and scalable data source for robot learning.
Our current setup relies on handheld grippers that match the robot's gripper and on action-labeled robot data to train the teacher.
Extending our method to videos of bare hands and to other robots, while reducing the robot data it needs, is a promising direction for future work.

\section*{LLM Usage Statement}
We used ChatGPT (OpenAI) and Claude (Anthropic) to assist with grammar correction in the manuscript and with code modification and debugging.
The authors reviewed and verified the resulting text and code and take full responsibility for the final work.

{
    \small
    \bibliographystyle{ieeenat_fullname}
    \bibliography{main,refs}
}

\clearpage
\twocolumn[
  \centering
  \Large
  \textbf{Appendix} \\
  \vspace{1.0em}
]
\appendix

\section{Training Procedure}
\label{sec:supp:algorithm}

Algorithm~\ref{alg:ssidm} summarizes the full procedure of Semi-Supervised IDM (Section~\ref{sec:method:ssidm}).

\begin{algorithm}[h]
\caption{Semi-Supervised IDM}
\label{alg:ssidm}
\begin{algorithmic}[1]
\REQUIRE Robot data $\mathcal{D}_R$, human videos $\mathcal{D}_H$
\STATE \textsc{// Stage 1: 2-view teacher}
\STATE Initialize $\theta_T$ from the pretrained backbone
\FOR{each gradient step}
\STATE Sample $(o_t,o_{t+k},a)\sim\mathcal{D}_R$
\STATE Optimize $\ell_{\theta_T}(o_t,o_{t+k},a)$ in~\eqref{eq:supp:hl-loss} with respect to $\theta_T$
\ENDFOR
\STATE \textsc{// Pseudo-action generation}
\STATE Initialize pseudo-labeled data $\hat{\mathcal{D}}_H \leftarrow \emptyset$
\FOR{each $(o_t,o_{t+1})$ in $\mathcal{D}_H$}
\STATE Predict pseudo-action $\hat a \leftarrow f_{\theta_T}(o_t,o_{t+1})$
\STATE Store $\hat{\mathcal{D}}_H \leftarrow \hat{\mathcal{D}}_H \cup \{(o_t,o_{t+1},\hat a)\}$
\ENDFOR
\STATE \textsc{// Stage 2: 3-view student}
\STATE Initialize $\theta_S$ from the pretrained backbone
\FOR{each gradient step}
\STATE Sample $(o_t,o_{t+k},a)\sim\mathcal{D}_R$ and $(o_t,o_{t+1},\hat a)\sim\hat{\mathcal{D}}_H$
\STATE Augment human pairs: $(o_t,o_{t+1})\leftarrow\mathcal{A}(o_t,o_{t+1})$
\STATE Optimize the objective in~\eqref{eq:method:cotrain} with respect to $\theta_S$
\ENDFOR
\STATE \textbf{return} $f_{\theta_S}$
\end{algorithmic}
\end{algorithm}

\section{IDM Architecture and Loss}
\label{sec:supp:idm}

\paragraph{Architecture.}
We use a DINOv3-pretrained ViT-L/16~\cite{simeoni2025dinov3} as the backbone, followed by a linear action head.
At each time step, we vertically stack the camera views into a single image. We concatenate the patch tokens of $o_t$ and $o_{t+k}$ and process them in a single transformer pass. Spatial rotary position embeddings (RoPE)~\cite{su2024roformer,heo2024rope} encode patch locations, while fixed temporal offsets distinguish the two frames. After the final layer normalization, we mean-pool the output tokens and feed the pooled feature to the action head.

\paragraph{Action prediction and loss.}
We model each action component as a distribution over $B=256$ uniform bins. For each component, the bin range is fixed to the 1st and 99th percentiles of robot training targets and shared across domains. Let $p_{jb}$ denote the softmax probability that the IDM assigns to bin $b$ of component $j$ given $(o_t,o_{t+k})$, and $c_{jb}$ the center of that bin. The predicted action $\hat a$ is the expectation over bin centers:
\begin{equation}
  \hat a_j
  =\sum_{b=1}^{B}c_{jb}\,p_{jb}.
  \label{eq:supp:expectation}
\end{equation}
For training, HL-Gauss~\cite{imani2018improving} turns each scalar target $a_j$ into a target distribution over the bins. We clip $a_j$ to the bin range, center a Gaussian on it with a standard deviation of half a bin width, and set the target probability $q_{jb}$ of bin $b$ to the Gaussian mass inside that bin, normalized over the bin range. The loss of the IDM on a pair $(o_t,o_{t+k})$ with target action $a$ is the cross-entropy between the target and predicted distributions, averaged over the action components:
\begin{equation}
  \ell_\theta(o_t,o_{t+k},a)
  =-\frac{1}{14}\sum_{j=1}^{14}\sum_{b=1}^{B}
    q_{jb}\log p_{jb}.
  \label{eq:supp:hl-loss}
\end{equation}

\section{IDM Training Details}
\label{sec:supp:idmtrain}

Table~\ref{tab:supp:idm} lists the training settings of our IDMs.
Each view is resized to 96$\times$256, so $o_t$ is a 192$\times$256 image for 2-view IDMs and a 288$\times$256 image for 3-view IDMs.
All IDMs are trained for 10 epochs over the robot data with AdamW~\cite{loshchilov2019decoupled}.

\begin{table}[h]
  \centering
  \footnotesize
  \setlength{\tabcolsep}{3.5pt}
  \begin{tabular}{@{}lcc@{}}
    \toprule
    & \makebox[54.5pt]{Teachers} & \makebox[54.5pt]{Students} \\
    \midrule
    Robot data & \multicolumn{2}{c}{$\sim$700 hours} \\
    Human videos & -- & 2{,}000 hours \\
    Robot : human pairs & -- & 1 : 1 \\
    Frame gap $k$ (robot / human) & 1--8 / -- & 1--8 / 1 \\
    Epochs over robot data & \multicolumn{2}{c}{10} \\
    Random crop & 95\% & -- \\
    \midrule
    Input size per view & \multicolumn{2}{c}{96$\times$256} \\
    Frame rate & \multicolumn{2}{c}{10\,Hz} \\
    Peak LR (backbone / head) & \multicolumn{2}{c}{1e-4 / 6e-4} \\
    Schedule & \multicolumn{2}{c}{linear warmup, cosine decay to 10\%} \\
    Weight decay (backbone / head) & \multicolumn{2}{c}{0.05 / 0.03} \\
    Gradient clipping & \multicolumn{2}{c}{1.0} \\
    Color jitter & \multicolumn{2}{c}{$\pm$10\%, hue $\pm$0.02} \\
    Gaussian blur & \multicolumn{2}{c}{$\sigma\in[0.1,0.5]$} \\
    Augmentation probability & \multicolumn{2}{c}{0.5} \\
    Precision & \multicolumn{2}{c}{BF16, FP32 master weights} \\
    \bottomrule
  \end{tabular}
  \caption{\textbf{IDM training settings.} Settings are shared by the 2-view and 3-view IDMs. Color jitter scales brightness, contrast, and saturation.}
  \label{tab:supp:idm}
\end{table}

\section{Latent-Action Baselines}
\label{sec:supp:latent}

Latent-action models learn from videos without action labels: they infer a latent from a pair of frames and train it to predict the later frame from the earlier frame.
This latent represents the visual change between the two frames.
Since it is not a metric action, an action head or decoder trained with action-labeled robot data maps it to robot actions.
We compare with two such models, LAPA~\cite{ye2025latent} and CLAM~\cite{liang2025clam}, in Figure~\ref{fig:vive_main}~(c).

\paragraph{LAPA.}
LAPA learns discrete latent actions. An encoder maps a frame pair to a vector-quantized latent, and a decoder reconstructs the later frame from the earlier frame and this latent; no action labels are used.
In the original work, these latent actions serve as pretraining targets for a VLA, which is then fine-tuned on robot actions.
To obtain metric actions from the latent model itself, we freeze its encoder and train an action head on its pre-quantization features with ground-truth actions from the robot data.
The head has the same output as our IDMs: HL-Gauss targets over the same bins (Appendix~\ref{sec:supp:idm}), decoded by the expectation.

\paragraph{CLAM.}
CLAM learns continuous latent actions.
As in LAPA, an encoder infers the latent from a frame pair and a decoder reconstructs the later frame from the earlier frame and the latent; we refer to this encoder as the latent IDM.
Unlike LAPA, CLAM grounds the latent in real actions during training: an action decoder is trained jointly on action-labeled robot data, and its loss is also back-propagated into the latent IDM.
We use this action decoder to predict actions directly, without a separate action head.

\paragraph{Training.}
We train both models on the same robot data and human videos as our students (Section~\ref{sec:exp:eval}), with the same 3-view input.
As for our students, each update samples robot and human frame pairs in equal proportions, with frame gaps $k\in\{1,\ldots,8\}$ on robot data and adjacent frames on human videos.
Human videos are used only for the frame-prediction objective: neither model receives human pseudo-actions.
Robot actions are used only for LAPA's action head and for CLAM's action decoder and joint loss.

\paragraph{Evaluation.}
Both models are evaluated in the same way as our IDMs (Section~\ref{sec:exp:eval}): each predicts the action between consecutive frames at 10\,Hz on the same 500 human episodes, and its tracker-to-flange transform is estimated from its own predictions.

\paragraph{Error analysis.}
To see how the two models fail, we compare the predicted and the true displacement over every 1-second window of the 500 human episodes (Table~\ref{tab:supp:latent}).
CLAM recovers only about half of the true displacement along the true direction, and its predicted direction deviates from the true one by 43\textdegree{}.
LAPA predicts the right amount of motion overall, but its direction error is 16\textdegree{}, three times that of our student, and its translation error is 1.5 to 2.5 times ours at every size of motion.
Both models also have a larger mean step error per episode, the part of the error that repeats at every step and therefore accumulates in the cumulative error.
LAPA's action head and CLAM's action decoder are trained with ground-truth actions from the robot training data.
Even so, on the 500 held-out robot episodes of Figure~\ref{fig:vive_main}~(a), their 1-second translation errors are 12.4\,mm and 22.2\,mm, against 2.4\,mm for our 3-view student (Table~\ref{tab:supp:latent}).
Together, these errors are consistent with information loss in the latent bottleneck~\cite{yoshimoto2026flexlam} (Section~\ref{sec:exp:prior}).

\begin{table}[h]
  \centering
  \small
  \setlength{\tabcolsep}{5pt}
  \begin{tabular}{@{}lccc@{}}
    \toprule
    & Ours & LAPA & CLAM \\
    \midrule
    \multicolumn{4}{@{}l}{Translation error (mm) by true displacement} \\
    \quad 0--5\,mm    & 3.0  & 4.5  & 8.5  \\
    \quad 5--10\,mm   & 3.7  & 6.9  & 10.2 \\
    \quad 10--20\,mm  & 4.9  & 10.4 & 15.1 \\
    \quad 20--40\,mm  & 7.3  & 15.7 & 24.8 \\
    \quad 40--80\,mm  & 11.1 & 24.4 & 41.3 \\
    \quad over 80\,mm & 18.5 & 46.2 & 76.8 \\
    \midrule
    Direction error (\textdegree{})        & 5.2  & 16.0 & 42.8 \\
    Mean step error per episode (mm)       & 0.14 & 0.64 & 1.10 \\
    \midrule
    Translation error on robot data (mm)   & 2.4  & 12.4 & 22.2 \\
    \bottomrule
  \end{tabular}
  \caption{\textbf{Error analysis of the latent-action baselines.}
  All rows except the last use the 500 human episodes. Translation errors are computed over 1-second windows grouped by true tracker displacement.
  Direction error is the median angle between the predicted and the true displacement over 1-second windows with at least 10\,mm of true displacement.
  Mean step error per episode is the norm of the mean error over the 0.1-second steps of one episode and arm, averaged over episodes and arms.
  The last row is the 1-second translation error on the 500 held-out robot episodes of Figure~\ref{fig:vive_main}~(a).}
  \label{tab:supp:latent}
\end{table}

\section{SLAM Baselines}
\label{sec:supp:slam}

We run two monocular SLAM systems, DROID-SLAM~\cite{teed2021droid} and ORB-SLAM3~\cite{campos2021orb}, on each wrist video separately.
Visual SLAM estimates the camera trajectory of a video by matching image content across frames and optimizing the camera poses and the scene geometry so that these matches are geometrically consistent.
ORB-SLAM3 is a feature-based system: it tracks sparse ORB keypoints and refines keyframe poses and map points with bundle adjustment.
DROID-SLAM is a learned system: a recurrent network predicts dense correspondences between frames, and a dense bundle adjustment layer updates the camera poses and per-pixel depth.
With a single camera, both recover translation only up to an unknown scale, which we fit to ground truth as described below.

\paragraph{Input.}
Both methods receive the same wrist frames as the IDMs, at 10\,Hz (every third frame of the 30\,Hz recording).
Higher frame rates do not consistently help: on 28 episodes, running DROID-SLAM at 15 or 30\,Hz raised its 0.1-second and 1-second errors by up to 10\%, and changed its cumulative errors by $-12$\% to $+7$\%.
Frames are undistorted with the intrinsics calibrated on a robot wrist camera, which is the same model as the cameras on the handheld grippers.
Since the gripper stays fixed in the lower 42\% of each image and violates the static-scene assumption of SLAM, we remove this region, as UMI masks its gripper~\cite{chi2024universal}.
DROID-SLAM receives the remaining image at 320$\times$136, the scale of its TUM-RGBD evaluation, and ORB-SLAM3 at 640$\times$278.
Both trajectories are saved after the whole episode is processed, so bundle adjustment can refine a pose with later frames, whereas an IDM sees only two frames per prediction.

\paragraph{DROID-SLAM.}
We use its released code and weights without modification, with the parameters of its evaluation on TUM-RGBD, whose 640$\times$480 handheld videos match ours.
After tracking, it runs global bundle adjustment over all keyframes, adding edges between keyframes that view the same place, and then estimates the pose of every frame from its neighboring keyframes.
It never reports a tracking failure, so it returns a pose for every frame.

\paragraph{ORB-SLAM3.}
We run its released code (v1.0) in monocular mode with the provided EuRoC example, making only the changes needed to compile it, which do not affect its behavior.
The example feeds frames at their recorded rate, and since ORB-SLAM3 can start a new map after losing tracking, it saves the trajectory of the largest map.
The ORB extractor parameters are those of the provided TUM-RGBD settings.
A frame counts as tracked if ORB-SLAM3 returns a pose for it, but we exclude the frame at which tracking is lost, since its saved pose comes from the failed tracking step.
For 30.5\% of the wrist videos, ORB-SLAM3 ends without a map that contains keyframes and returns no trajectory.

\paragraph{Windows.}
A SLAM method is scored on the valid windows in which it returns a pose for every frame.
Its cumulative motion is scored only if it also returns a pose at the first valid frame, from which cumulative motion is measured.
ORB-SLAM3 is scored on 40\% of the 1-second windows, from 391 of the 500 episodes, and on 0.6\% of the cumulative windows, from 10 episodes; DROID-SLAM is scored on all windows.
On exactly the windows scored for ORB-SLAM3, the 3-view student's 1-second error is 9.06\,mm and 0.944\textdegree{}, against 26.7\,mm and 3.90\textdegree{} for ORB-SLAM3, and its cumulative error is 26.7\,mm and 2.30\textdegree{}, against 83.4\,mm and 12.8\textdegree{}.
The paired 95\% confidence interval of the difference excludes zero on all four metrics.

\begin{figure*}[t]
  \centering
  \includegraphics[width=0.8\textwidth]{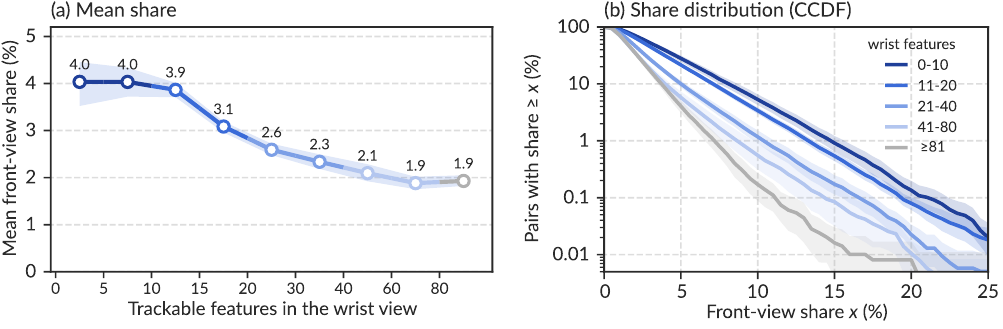}
  \caption{\textbf{Front-view share versus wrist-view feature points.}
  (a)~Mean front-view share against the number of Shi--Tomasi feature points in the arm's wrist view (last bin: more than 80).
  (b)~Fraction of samples whose front-view share is at least $x$, for five ranges of feature points (log scale), in the colors of (a).
  Shading indicates 95\% confidence intervals from bootstrapping over episodes.}
  \label{fig:supp:front}
\end{figure*}

\paragraph{Pose conversion and scale.}
We convert camera poses to flange poses with the robot wrist camera's mounting transform from a ChArUco hand--eye calibration, matching the flange frame used for IDM supervision.
As for LAPA and CLAM, we fit each SLAM method's tracker-to-flange transform to its own predictions for each recording block and arm.
Since monocular SLAM recovers a trajectory only up to scale, monocular evaluations align the estimated trajectory to the ground truth with a similarity transform.
We likewise give each episode and arm its own scale fitted to the VIVE ground truth, but solve for it by least squares jointly with a tracker-to-flange transform on the scored 1-second windows rather than by trajectory alignment.
A wrist video without a scored 1-second window cannot be scaled and is not scored.
Rotation does not depend on the scale.

\paragraph{Error analysis.}
The errors of both methods are heavy-tailed.
The median 1-second translation error is 13.7\,mm for DROID-SLAM and 8.7\,mm for ORB-SLAM3 on the windows it tracks, against 6.2\,mm for our 3-view student, but the 90th percentile is 72.3\,mm and 50.4\,mm, against 20.7\,mm.
Note that both systems are evaluated in their papers primarily by the absolute trajectory error of whole sequences~\cite{teed2021droid,campos2021orb}, not by the motion over a second that an action label requires.

\section{Latent-Space Analysis}
\label{sec:supp:tsne}

This section details the analysis of Section~\ref{sec:exp:analysis} that compares how each IDM represents human and robot videos (Figure~\ref{fig:latent_tsne}).
We use 300 held-out human--robot recording pairs, where both recordings in each pair show the same task.
From each recording, we sample 50 evenly spaced windows of two adjacent frames.
We then match human and robot windows by their actions: ground-truth actions for robot windows and the 2-view teacher's pseudo-actions for human windows.
After standardizing each action dimension over all windows, we match a human window with a robot window when each is the other's nearest neighbor in this action space, searched over all recordings.
We keep a match only if the two arms together translate by at least 2\,mm in both windows, which excludes nearly static windows.
We take the 1024-D input to each IDM's action head as the latent representation of a window.
For each matched window, we compute the fraction of its 10 nearest matched windows in this latent space that come from the same domain, excluding windows from the same recording, and report the mean over all matched windows.
For Figure~\ref{fig:latent_tsne}, we embed the latents of each IDM independently with t-SNE~\cite{vandermaaten2008visualizing}.

\section{Front-View Attribution}
\label{sec:supp:front}

This section details the analysis of Section~\ref{sec:exp:analysis} that tests whether the 3-view student uses the front view on human videos.
We analyze every pair of adjacent frames from 432 held-out human episodes, the validation split of our human videos.
Each arm of each pair is one sample.

\paragraph{Wrist-view feature points.}
We measure the visual evidence in a wrist view by counting Shi--Tomasi corners~\cite{shi1994good} at $t+1$ in the arm's 96$\times$256 wrist image, with a fixed detection threshold and non-maximum suppression.

\paragraph{Front-view share.}
We compute exact Shapley attributions~\cite{shapley1953value,lundberg2017unified} over all eight combinations of the three views, removing a view by replacing its image at $t+1$ with its image at $t$.
For each arm, let $\phi_v$ denote the attribution of view $v$ to the six motion axes of that arm, each standardized by the standard deviation of its prediction over the analyzed pairs.
The front-view share is $\|\phi_{\mathrm{F}}\|_1 / \sum_v\|\phi_v\|_1$.

\paragraph{Results.}
Figure~\ref{fig:supp:front} shows that the student relies more on the front view when the arm's wrist view has fewer feature points.
The mean share rises from 1.9\% for wrist images with more than 80 feature points to 4.0\% for those with at most 10.
The share is small on average, but its distribution has a long tail when the wrist view has few feature points (Figure~\ref{fig:supp:front}~(b)).
The samples in Figure~\ref{fig:front_grid}~(a) come from this tail, with shares of 19--23\%.

\paragraph{Pixel-level attribution.}
The heatmaps in Figure~\ref{fig:front_grid} show positive Integrated Gradients~\cite{sundararajan2017axiomatic}, with 16 steps and the baseline $(o_t,o_t)$, for the analyzed arm's translation and rotation along their predicted change directions.
We normalize the two maps separately, weight them by the standardized motion magnitudes, sum them, and smooth the result in each view.
We then normalize across the three views and show all front-view maps on one color scale.
Panel (a) shows three of the samples with the largest front-view share among those with at most 10 feature points, from different episodes and scenes.
Panel (b) shows three samples with more than 80 feature points whose share is closest to the mean of that group.

\section{Progress Success Rate}
\label{sec:supp:progress}

Both real-robot experiments, the robot replay (Section~\ref{sec:exp:replay}) and the policy evaluation (Section~\ref{sec:exp:policy}), report the progress success rate.
We divide each task into subgoals (Table~\ref{tab:supp:subgoals}) and score each run by the fraction of subgoals it completes.
A run therefore scores 0 when it completes no subgoal and 1 only when it completes the whole task.
Pick \& Place, Folding Towel, and Cap Removal have two subgoals each, so their scores are 0, 0.5, or 1.
Hanging Cup has four, because each of its two cups must be grasped and then hung, so its scores come in steps of 0.25.
The progress success rate is the mean score over runs, and we use the same subgoals for every IDM and every policy.

\begin{table}[h]
  \centering
  \small
  \setlength{\tabcolsep}{3.5pt}
  \begin{tabular}{@{}lp{0.7\linewidth}@{}}
    \toprule
    Task & Subgoals \\
    \midrule
    Pick \& Place & (1) One can is placed in the basket. (2) The other can is placed in the basket. \\ \addlinespace
    Folding Towel & (1) The towel is grasped with at least one gripper. (2) The towel is folded in half. \\ \addlinespace
    Cap Removal & (1) The marker is lifted. (2) The cap is removed. \\ \addlinespace
    Hanging Cup & For each of the two cups: (1) the cup is grasped; (2) the cup is hung on a hook. \\
    \bottomrule
  \end{tabular}
  \caption{\textbf{Task subgoals.} A run scores the fraction of subgoals it completes. Pick \& Place is evaluated only in the policy experiment.}
  \label{tab:supp:subgoals}
\end{table}

\section{Robot Replay}
\label{sec:supp:replay}

\paragraph{Setup and initialization.}
Human demonstrations and robot replays use the same desk and environment, with matched task setups across IDMs and repetitions.
A fixed ChArUco board~\cite{opencvcharuco} provides a common spatial reference.
We combine the demonstration's initial wrist-camera pose relative to the board with the calibrated rigid camera--flange transform to recover the initial flange pose of each arm in the board frame.
The robot arms are initialized at the corresponding poses in this shared reference frame.

\paragraph{Protocol.}
For each human video, an IDM predicts the action between every pair of consecutive frames at 10\,Hz ($k=1$).
For each arm, we chain the predicted relative flange poses from the first frame,
\begin{equation}
  \hat{T}_{t+1}=\hat{T}_{t}\,\Delta\hat{T}_{t},
  \label{eq:supp:waypoints}
\end{equation}
where $\Delta\hat{T}_{t}$ is the relative flange pose that the IDM predicts for the pair $(o_t,o_{t+1})$ (Section~\ref{sec:method:setup}) and $\hat{T}_0$ is the robot's flange pose after the initial alignment.
This gives a sequence of flange waypoints for each arm, and the predicted gripper state gives the gripper command at each waypoint.
The waypoints are computed before the replay and are not updated from the robot's observations.
For each arm, a joint impedance controller tracks the inverse-kinematics solution of the current waypoint, and the replay advances to the next waypoint once the position error is below 1\,mm and the rotation error below 0.5\textdegree{} (or after 3 seconds).
Waiting at each waypoint reduces the effect of the controller's tracking lag, at the cost of running more slowly than the demonstration.
Every IDM is replayed on the same five demonstrations per task, three times each.

\paragraph{Scoring.}
Each replay is scored by the fraction of task subgoals it completes (Appendix~\ref{sec:supp:progress}).
The score of a demonstration is the mean of its three replays.
In Figure~\ref{fig:robot_replay}, a bar is the mean over the five demonstration scores, which equals the mean over the 15 replays.
The error bar is one standard error across the five demonstration scores, since the three replays of a demonstration execute the same waypoints.
Table~\ref{tab:supp:replay_counts} lists the number of replays at each score.

\begin{table}[h]
  \centering
  \footnotesize
  \setlength{\tabcolsep}{3pt}
  \begin{tabular}{@{}lccccccccc@{}}
    \toprule
    & \multicolumn{3}{c}{Hanging Cup} & \multicolumn{3}{c}{Cap Removal} & \multicolumn{3}{c}{Folding Towel} \\
    \cmidrule(lr){2-4} \cmidrule(lr){5-7} \cmidrule(l){8-10}
    IDM & 0 & 0.5 & 1 & 0 & 0.5 & 1 & 0 & 0.5 & 1 \\
    \midrule
    2-view teacher & 8 & 4 & 3 & 10 & 5 & 0 & 11 & 2 & 2 \\
    3-view teacher & 12 & 3 & 0 & 11 & 4 & 0 & 15 & 0 & 0 \\
    2-view student & 8 & 4 & 3 & 6 & 5 & 4 & 3 & 4 & 8 \\
    3-view student (ours) & 3 & 7 & 5 & 3 & 4 & 8 & 2 & 4 & 9 \\
    \bottomrule
  \end{tabular}
  \caption{\textbf{Replay scores.} Number of replays at each score, out of 15 per IDM and task. No Hanging Cup replay scored 0.25 or 0.75.}
  \label{tab:supp:replay_counts}
\end{table}

\section{Policy Implementation Details}
\label{sec:supp:policy}

We use the same policy architecture and training settings for all tasks and for both fine-tuning datasets in Section~\ref{sec:exp:policy}.
Table~\ref{tab:supp:policy} lists the hyperparameters.

\begin{table}[ht]
  \centering
  \footnotesize
  \setlength{\tabcolsep}{3.5pt}
  \begin{tabular}{@{}lcc@{}}
    \toprule
    & Pretraining & Fine-tuning \\
    \midrule
    Data & Human, $\sim$8{,}000 hours & 100 demos/task \\
    Initialization & SigLIP~2 & Pretrained policy \\
    Length & 1 epoch & 10{,}000 steps \\
    Batch size & 384 & 32 \\
    Peak LR (enc.\ / other) & 3e-5 / 1e-4 & 3e-6 / 1e-5 \\
    Warmup (enc.\ / other) & 25k / 10k & 500 / 500 \\
    Weight decay (enc.\ / other) & 0.01 / 0.05 & 0 / 0.001 \\
    GPUs & 16$\times$B200 & 8$\times$B200 \\
    \midrule
    Image size (3 views) & \multicolumn{2}{c}{192$\times$256} \\
    Observation steps & \multicolumn{2}{c}{3, 0.8 seconds apart} \\
    Action chunk & \multicolumn{2}{c}{8 actions at 10\,Hz} \\
    Inference flow steps & \multicolumn{2}{c}{4} \\
    Precision & \multicolumn{2}{c}{BF16, FP32 master weights} \\
    \bottomrule
  \end{tabular}
  \caption{\textbf{Policy hyperparameters.} ``Enc.'' is the SigLIP~2 vision encoder; ``other'' covers the transformer and the action head.}
  \label{tab:supp:policy}
\end{table}

\paragraph{Architecture.}
A SigLIP~2 ViT-L/16 vision encoder~\cite{tschannen2025siglip}, initialized from the released weights and trained end-to-end, encodes each of the three camera views at 192$\times$256.
The SigLIP~2 text encoder encodes the instruction and is kept frozen.
A 12-layer transformer with hidden size 2{,}560 processes the instruction tokens followed by, for each observation step, the image tokens of the three views and eight action tokens.
Attention is causal across observation steps and bidirectional among the action tokens of the same step.
All other parameters are randomly initialized before pretraining.
The policy receives no proprioceptive state.

\paragraph{Observations and actions.}
The policy uses up to three observation steps spaced 0.8 seconds apart, and each step predicts eight actions.
Each action follows the definition in Section~\ref{sec:method:setup}: the relative flange motion between consecutive frames and the gripper state at the next frame, 14 dimensions for both arms.
For human demonstrations, both come from our 3-view student IDM.
The IDM predicts the gripper state seen in the video, which at a grasp stops where the fingers touch the object, so commanding it directly would close the robot gripper with little grip force.
For the human fine-tuning demonstrations only, we therefore raise the predicted gripper state $g\in[0,1]$ (1 is fully closed) by $0.1\,c$ and clip the result to 1, where $c\in[0,1]$ rescales $g$ between its 1st and 99th percentiles within the episode and arm, so that the most closed states of an episode are raised by up to 0.1 and open states are unchanged.
For robot demonstrations, the relative motion is computed from the recorded flange poses, and the gripper state is the commanded gripper position.
Each action dimension is normalized by its quantiles over the training data, which are recomputed for each fine-tuning dataset.
The instruction is the task description (e.g., ``Grasp the pink towel and fold it in half'' for Folding Towel).

\paragraph{Training.}
The policy is trained with the flow-matching loss~\cite{lipman2023flow} on all action tokens, with the noise level sampled independently for each token.
At inference, it generates each chunk with four Euler steps.
We use AdamW~\cite{loshchilov2019decoupled} with linear warmup followed by cosine decay and separate learning rates for the vision encoder and for the other parameters.
Pretraining on about 8{,}000 hours of human demonstrations runs for one epoch, and the resulting checkpoint initializes every fine-tuning run in Table~\ref{tab:supp:policy_results} and is also evaluated without fine-tuning (Section~\ref{sec:exp:policy}).
Fine-tuning keeps the pretrained action head and runs for 10{,}000 steps with learning rates ten times lower than in pretraining.
We repeat each fine-tuning run with three random seeds.

\paragraph{Robot execution.}
The policy predicts relative flange motion, but the arm does not track motion commands exactly, so sending the prediction directly as a command would not produce the intended motion.
We therefore use a linear model~\cite{lee2026space} that maps a desired motion to the control command that produces it.
This model is calibrated on the robot with random arm motions, without any task demonstrations, and is updated online during each rollout from the motion the arm actually achieves.
We use it for both policies.

\paragraph{Evaluation.}
We run each fine-tuned policy 10 times per task and score each run by the fraction of task subgoals it completes (Appendix~\ref{sec:supp:progress}).
Table~\ref{tab:supp:policy_results} reports the progress success rate of each task, and Table~\ref{tab:supp:policy_counts} lists the number of runs at each score.

\paragraph{Pretraining ablation.}
To test the effect of pretraining, we also train the Human policy without it, on the same 100 demonstrations per task.
This policy starts from the SigLIP~2 encoders, with all other parameters randomly initialized.
We train it for 10{,}000 steps, as in fine-tuning, but with the learning rates used for pretraining (Table~\ref{tab:supp:policy}).
We use three random seeds and run each resulting policy 10 times per task.
We also run the pretrained policy without fine-tuning 10 times per task.
Both policies score 0\% in every run.

\begin{table}[h]
  \centering
  \footnotesize
  \setlength{\tabcolsep}{6pt}
  \begin{tabular}{@{}lcc@{}}
    \toprule
    Task & Human & Robot \\
    \midrule
    Pick \& Place & 78.3 $\pm$ 12.6 & 91.7 $\pm$ 5.8 \\
    Folding Towel & 70.0 $\pm$ 5.0 & 81.7 $\pm$ 7.6 \\
    Cap Removal & 41.7 $\pm$ 5.8 & 63.3 $\pm$ 5.8 \\
    Hanging Cup & 39.2 $\pm$ 9.5 & 43.3 $\pm$ 6.3 \\
    \midrule
    Average & 57.3 $\pm$ 4.4 & 70.0 $\pm$ 3.2 \\
    \bottomrule
  \end{tabular}
  \caption{\textbf{Policy progress success rate (\%).} Mean $\pm$ standard deviation over three fine-tuning seeds, with 10 runs per seed. For the average, the standard deviation is propagated from the per-task values, since the fine-tuning runs of different tasks are independent.}
  \label{tab:supp:policy_results}
\end{table}

\begin{table}[h]
  \centering
  \footnotesize
  \setlength{\tabcolsep}{5pt}
  \begin{tabular}{@{}llccccc@{}}
    \toprule
    Task & Policy & 0 & 0.25 & 0.5 & 0.75 & 1 \\
    \midrule
    Pick \& Place & Human & 3 & -- & 7 & -- & 20 \\
    & Robot & 1 & -- & 3 & -- & 26 \\ \addlinespace
    Folding Towel & Human & 5 & -- & 8 & -- & 17 \\
    & Robot & 0 & -- & 11 & -- & 19 \\ \addlinespace
    Cap Removal & Human & 8 & -- & 19 & -- & 3 \\
    & Robot & 7 & -- & 8 & -- & 15 \\ \addlinespace
    Hanging Cup & Human & 0 & 17 & 9 & 4 & 0 \\
    & Robot & 1 & 14 & 9 & 4 & 2 \\
    \bottomrule
  \end{tabular}
  \caption{\textbf{Policy run scores.} Number of runs at each score, out of 30 per policy and task (three seeds with 10 runs each). Scores of 0.25 and 0.75 exist only for Hanging Cup, which has four subgoals.}
  \label{tab:supp:policy_counts}
\end{table}

\section{Tracker Accuracy}
\label{sec:supp:tracker}

We measure the error of the VIVE tracker ground truth (Section~\ref{sec:exp:eval}) by mounting a tracker on a robot arm and comparing its motion with the arm's forward kinematics.

\paragraph{Setup.}
A VIVE tracker is rigidly attached to the end effector of a 7-DoF arm and tracked by four base stations, the same number as in the human recordings.
Tracker poses and joint angles are timestamped on the same host clock, and joint angles are converted to end-effector poses by forward kinematics.

\paragraph{Motions.}
The arm performs 150\,mm straight strokes at 10, 30, and 50\,mm/s, 60\textdegree{} rotations about each end-effector axis at 10, 20, and 30\textdegree/s, and circles of 50\,mm radius at 10, 30, and 50\,mm/s.
Each speed has five round trips, or five laps in each direction for circles.

\paragraph{Results.}
The tracker error is $0.94\pm0.31$\,mm / $0.36\pm0.05$\textdegree{} at 1 second and $1.78\pm1.09$\,mm / $0.50\pm0.12$\textdegree{} for cumulative motion (mean $\pm$ standard deviation over episodes).
To test whether this error can bias the comparisons, we split it for each end-effector axis into a constant offset, a scale error given by the least-squares slope of tracker motion on kinematic motion, and the remainder.
Offsets are below 0.11\,mm and 0.02\textdegree{}, slopes lie between 0.987 and 1.011, and the remainder accounts for at least 97\% of the mean squared error at 1 second and at least 77\% for cumulative motion.
The tracker error is therefore mostly zero-mean noise; it adds to the error of every method scored against the same tracker poses but favors none.

\end{document}